\documentclass[conference]{IEEEtran}
\IEEEoverridecommandlockouts

\usepackage{cite}
\usepackage{amsmath,amssymb,amsfonts}
\usepackage{algorithmic}
\usepackage{graphicx}
\usepackage{textcomp}
\usepackage{xcolor}
\usepackage{url}
\usepackage{orcidlink}
\usepackage{adjustbox}
\usepackage{subfig}
\usepackage[letterpaper,
            top=0.75in,        
            bottom=1in,  
            left=0.625in,    
            right=0.625in]   
            {geometry}
\usepackage{booktabs}   
\usepackage{multirow}   
\usepackage{array}      
\usepackage{tabularx}   
\def\BibTeX{{\rm B\kern-.05em{\sc i\kern-.025em b}\kern-.08em
    T\kern-.1667em\lower.7ex\hbox{E}\kern-.125emX}}
\begin{document}


\title{A Physics-Informed EKF with Cross-Covariance Awareness for Underwater Navigation}

\author{\IEEEauthorblockN{1\textsuperscript{st} Arup Kumar Sahoo\orcidlink{0000-0003-4515-7434}}
\IEEEauthorblockA{\textit{The Hatter Department of Marine Technologies} \\
\textit{Charney School of Marine Sciences}\\
\textit{University of Haifa}\\
Haifa-3498838, Israel \\
asahoo@campus.haifa.ac.il}
\and
\IEEEauthorblockN{2\textsuperscript{nd} Itzik Klein\orcidlink{0000-0001-7846-0654}}
\IEEEauthorblockA{\textit{The Hatter Department of Marine Technologies} \\
\textit{Charney School of Marine Sciences}\\
\textit{University of Haifa}\\
Haifa-3498838, Israel \\
kitzik@univ.haifa.ac.il}

}

\maketitle

\begin{abstract}

Accurate underwater navigation is commonly performed using inertial sensors and a Doppler velocity log. Recently, a physics-informed inertial dead-reckoning approach offered an externally-derived inertial-based update to the navigation filter, creating a correlation between the measurement and process noise covariances. In this work, a physics-informed extended Kalman filter (EKF) with cross-covariance awareness framework is proposed for navigation of autonomous underwater vehicles (AUVs). Unlike conventional EKF that assumes independence between process and measurement errors, the proposed method explicitly incorporates the cross-covariance within the filter. This enables improved uncertainty modeling and more consistent state estimation in underwater environments. The framework is evaluated using real-world AUV trajectories. Experimental results demonstrate that the proposed cross-covariance-aware formulation consistently improves navigation accuracy. For unseen test data, the proposed method achieves an improvement of 34\% over the baseline. The proposed framework provides a theoretically grounded and physically consistent solution for robust underwater inertial navigation.
\end{abstract}


\section{Introduction}\label{sec:intro}
\noindent
An autonomous underwater vehicle (AUV) is a self-propelled robotic platform capable of maneuvering autonomously in a marine environment. They are used in a wide range of applications, such as seafloor mapping, underwater construction and inspection, environmental monitoring, and studying marine life~\cite{ridao2010visual,barrett2010autonomous,  tiwari2025multi, qiao2026auvs,tziourtzioumis2026design}. To accomplish these tasks accurately and robustly, precise underwater navigation is required.
Unlike ground and aerial systems, underwater platforms have no access to global navigation satellite system (GNSS) measurements.  Therefore, AUVs are heavily dependent on onboard sensors for underwater navigation~\cite{zhang2023autonomous,sirenden2026review}.

\noindent

\noindent
Commonly, inertial sensors are fused with Doppler velocity log (DVL) measurements or other external aiding hardware~\cite{klein2020continuous, majumder2024safe,kang2026hybrid,  levy2026adaptive}. 
However, reliance on external aiding sensors increases the cost and complexity of the navigation system. Therefore, improving navigation performance using only onboard inertial measurements remains an important research direction.


\noindent
The advances of neural networks and the growing availability of computational resources have accelerated the adoption of hybrid learning-based models with advanced filtering techniques for inertial navigation in AUVs. Recently, a physics-informed inertial dead-reckoning (PiDR)~\cite{sahoo2026pidr} framework was introduced to exploit known inertial navigation dynamics together with experimental measurements. PiDR generates navigation-state estimates from inertial measurements, which can be employed as externally derived measurements for updating the navigation filter. In another research, Miao et al.~\cite{miao2026physics} proposed A-LUKF, a physics-guided filtering model for AUV navigation under degraded underwater scenarios. It demonstrates the growing interest in combining learning and physical knowledge for underwater navigation.
Learning-based methods have also been explored for DVL-based underwater navigation. For instance, DCNet~\cite{yampolsky2025dcnet} employed convolutional neural networks for DVL calibration, while UDON~\cite{zhang2025underwater} introduced a data-driven approach for underwater odometry using DVL measurements. 
Extending toward multi-sensor navigation, and DMIAN~\cite{batovs2026dmian} investigated learning-based inertial/DVL fusion by estimating navigation error states. Later, ResAlignNet~\cite{damari2026resalignnet} offered a neural-aided approach for estimating the transformation matrix between the DVL and inertial sensors. Under nominal operating conditions, these approaches have demonstrated improved underwater navigation performances.

\noindent
The extended Kalman filter (EKF)~\cite{bar2001estimation, titterton2004strapdown,farrell2008aided} is a commonly used filtering technique that addresses the nonlinear nature of the problem and minimizes estimation uncertainty. However, conventional Kalman filtering typically assumes that the process and measurement errors are statistically independent. 
This assumption is not valid when inertial sensors, in addition to their role in the process noise, are used to generate the external measurement updates.
This leads to correlated uncertainties that are ignored, for example, during fusion process as in~\cite{cohen2025enhancing}. As a result, the filter may experience degraded estimation accuracy and inconsistent covariance propagation.

\noindent
In this work, we propose a physics-informed EKF with cross-covariance awareness framework (CCA PiDR-EKF) for underwater navigation. Instead of assuming independent measurement noise, the proposed method incorporates empirically estimated cross-covariance into the filter update stage, thereby enabling statistical correlation between the two error sources.

\noindent
The main contributions of this work are summarized as follows:
\begin{enumerate}

    \item An EKF with cross-covariance awareness (CCA) framework that explicitly models the statistical dependence between the EKF prediction errors and PiDR measurement errors.
    
    \item A unified correlated fusion framework for underwater navigation in GNSS-denied environments.

\end{enumerate}

\noindent Experimental validation on real-world AUV dataset demonstrates improved navigation accuracy with a 34\% improvement over the baseline for the unseen test data.

\noindent The remainder of this paper is organized as follows: Section \ref{sec:2} formulates the problem and presents the mathematical foundation of PiDR.
Section~\ref{sec:3} introduces the proposed CCA PiDR-EKF framework. Section \ref{sec:4} presents the experimental results and performance analysis based on real-world AUV trajectories. Finally, Section
\ref{sec:5} concludes the findings of the paper and outlines directions for future research.


\section{Problem Formulation}\label{sec:2}

\noindent
The PiDR algorithm~\cite{sahoo2026pidr} estimates the navigation states directly from inertial measurements. Unlike purely data-driven methods, the proposed approach embeds inertial navigation constraints into the learning framework \cite{raissi2019physics,sahoo2025cl, chakraverty2025artificial}.
The PiDR estimates the navigation states directly from the measured IMU signals. 
 Let a neural network $\mathcal{N}_\theta$ approximate the navigation states as:
\begin{equation}
\hat{\mathbf{x}}(t)
=
\mathcal{N}_\theta
(t,\mathbf{f},\boldsymbol{\omega}),
\end{equation}
where $t$ denotes time, $\mathbf{f}\in\mathbb{R}^{3}$ is the specific-force vector measured by the accelerometer,  $\boldsymbol{\omega}\in\mathbb{R}^{3}$ is the angular-velocity vector measured by the gyroscope, and

\begin{equation}
\hat{\mathbf{x}}
=
[
\hat{\mathbf{p}}^{\top},
\hat{\mathbf{v}}^{\top},
\hat{\boldsymbol{\eta}}^{\top}
]^{\top}
\end{equation}
denotes the predicted position, velocity, and orientation states.

\noindent
The network is trained using a composite loss function that integrates both data-driven supervision and physics-based constraints. As such, the data loss is defined as

\begin{equation}
\mathcal{L}_{\text{data}} = \frac{1}{N} \sum_{i=1}^{N} \left(
\begin{aligned}
& w_p \|\hat{\mathbf{p}}^{(i)} - \mathbf{p}^{(i)}\|_2^2 \\
+& w_v \|\hat{\mathbf{v}}^{(i)} - \mathbf{v}^{(i)}\|_2^2 \\
+& w_\eta \|\hat{\boldsymbol{\eta}}^{(i)} - \boldsymbol{\eta}^{(i)}\|_2^2
\end{aligned}
\right).
\end{equation}
where ${\mathbf{p}}$, ${\mathbf{v}}$, and ${\boldsymbol{\eta}}$ represent the corresponding ground truth (GT) quantities. Here, $w_p$, $w_v$, and $w_{\eta}$ are weighting coefficients, and $N$ denotes the number of synchronized training samples.

\noindent
To enforce physical consistency, the PiDR framework constrains the residuals of the strapdown INS equations:

\begin{equation}
\mathbf{r}_{\mathrm{phys}}
=
\begin{bmatrix}
\dfrac{d\hat{\mathbf{p}}^{\,n}}{dt}
-
\mathbf{D}(\phi,h)\hat{\mathbf{v}}^{\,n}
\\
\dfrac{d\hat{\mathbf{v}}^{\,n}}{dt}
-
\left(
\mathbf{C}_{b}^{n}\mathbf{f}^{\,b}
-
(2\boldsymbol{\omega}_{ie}^{\,n}
+
\boldsymbol{\omega}_{en}^{\,n})
\times
\hat{\mathbf{v}}^{\,n}
+
\mathbf{g}^{\,n}
\right)
\\
\dfrac{d\mathbf{C}_{b}^{n}}{dt}
-
\left(
\mathbf{C}_{b}^{n}\boldsymbol{\Omega}_{ib}^{\,b}
-
(\boldsymbol{\Omega}_{ie}^{\,n}
+
\boldsymbol{\Omega}_{en}^{\,n})
\mathbf{C}_{b}^{n}
\right)
\end{bmatrix},
\end{equation}

\noindent
where, $\mathbf{C}_{b}^{n}$ denotes the body-to-navigation rotation matrix, $\mathbf{f}^{\,b}$ is the specific force vector measured in the body frame, $\mathbf{g}^{\,n}$ is the gravity vector expressed in the navigation frame, $\boldsymbol{\omega}_{ie}^{\,n}$ represents the Earth rotation rate, $\boldsymbol{\omega}_{en}^{\,n}$ denotes the transport-rate vector, and $\boldsymbol{\Omega}_{ib}^{\,b}$ is the skew-symmetric matrix associated with the body angular velocity.

\noindent
The learned PiDR module generates inertial-based measurements:
\begin{equation} \label{eq:12}
\mathbf{z}_k^{\mathrm{PiDR}}
=
\begin{bmatrix}
(\mathbf{p}_k^{\mathrm{PiDR}})^\top &
(\mathbf{v}_k^{\mathrm{PiDR}})^\top &
(\boldsymbol{\eta}_k^{\mathrm{PiDR}})^\top
\end{bmatrix}^{\top}
\in
\mathbb{R}^{9}.
\end{equation}

\noindent
The measurement model can be written as
\begin{equation} \label{eq:13}
\mathbf{z}_k^{\mathrm{PiDR}}
=
h(\mathbf{x}_k)
+
\mathbf{v}_k,
\end{equation}

\noindent
where $h(\mathbf{x}_k)$ is the corresponding
measurement function relating the EKF state to the measurement,
and $\mathbf{v}_k \sim \mathcal{N}(\mathbf{0},\mathbf{R}_k)$ is the
zero-mean Gaussian measurement noise with covariance matrix
$\mathbf{R}_k$, associated with the physics-informed measurements.





\section{Methodology}\label{sec:3}

\begin{figure*}[t]
\centering
\includegraphics[width=0.95\textwidth]{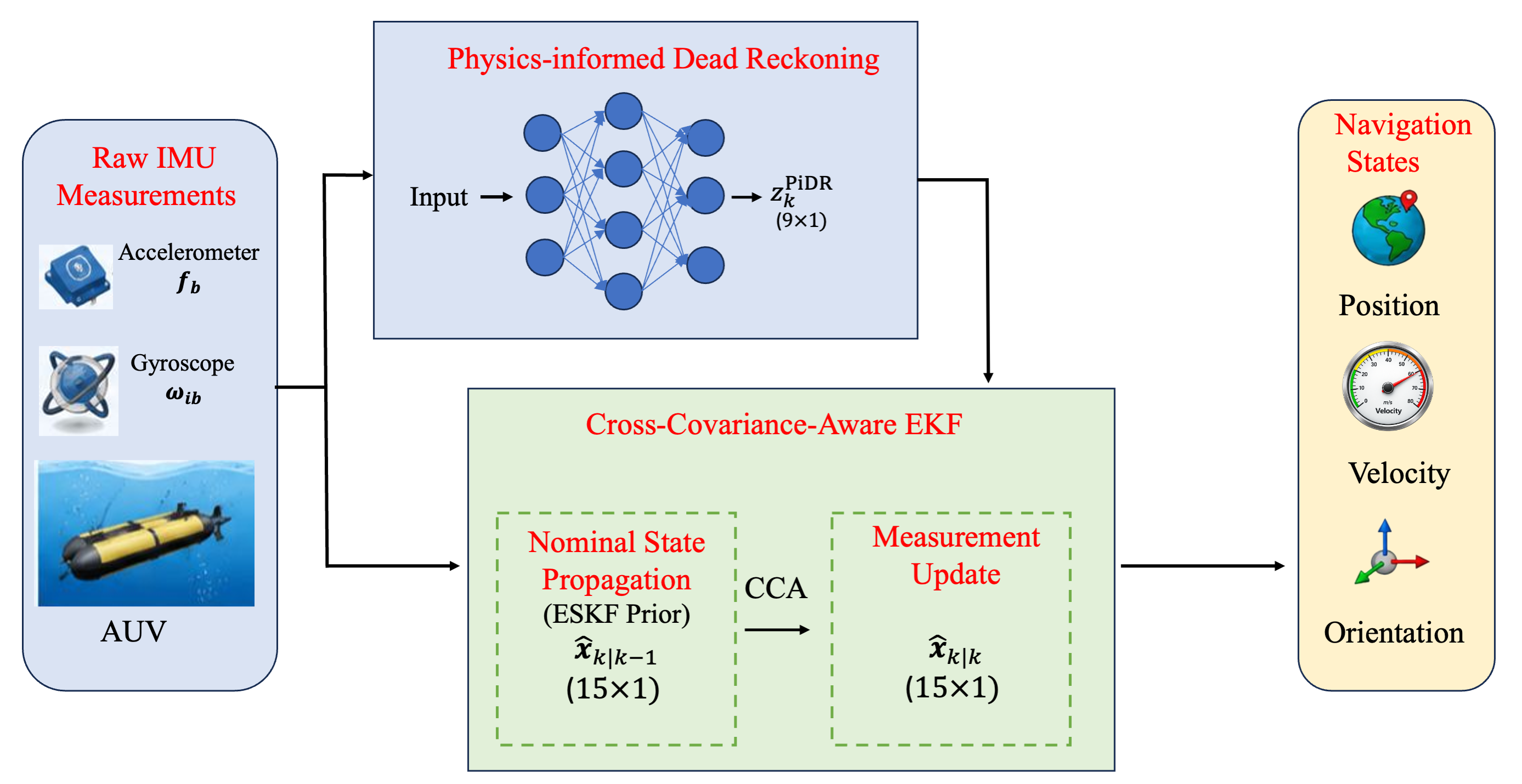}
\caption{Schematic diagram of CCA PiDR-EKF Model. }
\label{fig:pidr}
\end{figure*}

\noindent PiDR offers an externally-derived inertial-based update to the navigation filter, creating a correlation between the measurement and process noise covariances. To cope with the resulting cross-correlation, we offer to empirically calculate their cross-covariance matrix and introduce it within the EKF equations, as illustrated in Fig.~\ref{fig:pidr}.

\noindent
The physics-informed module generates measurements constrained by vehicle kinematics, while the EKF recursively estimates the corrected navigation state using CCA updates.

\noindent
The proposed filter employs an error-state EKF formulation for improved numerical stability. The error-state vector is defined as
\begin{equation}
\delta \mathbf{x}_k =
\begin{bmatrix}
\delta \mathbf{p}_k^\top &
\delta \mathbf{v}_k^\top &
\delta \boldsymbol{\eta}_k^\top &
\delta \mathbf{b}_{g,k}^\top &
\delta \mathbf{b}_{a,k}^\top
\end{bmatrix}^\top
\in \mathbb{R}^{15}.
\end{equation}

\noindent where $\delta \mathbf{p}_k \in \mathbb{R}^3$ is the position error,
$\delta \mathbf{v}_k \in \mathbb{R}^3$ is the velocity error,
$\delta \boldsymbol{\eta}_k \in \mathbb{R}^3$ is the orientation error,
$\delta \mathbf{b}_{g,k} \in \mathbb{R}^3$ is the gyroscope bias error, and
$\delta \mathbf{b}_{a,k} \in \mathbb{R}^3$ is the accelerometer bias error.
The subscript $k$ denotes the discrete time step.

\noindent
The covariance prediction step is
\begin{equation}
\mathbf{P}_{k|k-1}
=
\mathbf{F}_k
\mathbf{P}_{k-1|k-1}
\mathbf{F}_k^\top
+
\mathbf{Q}_k,
\end{equation}
where $\mathbf{F}_k$ denotes the linearized system matrix and $\mathbf{Q}_k$ is the process noise covariance.

\noindent

\noindent
The measurement residual is given by using \eqref{eq:12} and \eqref{eq:13}
\begin{equation}
\mathbf{r}_k
=
\mathbf{z}_k^{\mathrm{PiDR}}
-
h(\hat{\mathbf{x}}_{k|k-1}),
\end{equation}
where $h(\cdot)$ maps the predicted navigation state to the PiDR measurement space.
\noindent
The corresponding linearized measurement model is
\begin{equation}
\mathbf{r}_k
=
\mathbf{H}_k
\delta \mathbf{x}_k^{-}
+
\mathbf{v}_k,
\end{equation}
where $\mathbf{v}_k$ is the PiDR measurement noise and the measurement matrix is
\begin{equation}
\mathbf{H}_k =
\begin{bmatrix}
\mathbf{I}_3 & \mathbf{0}_3 & \mathbf{0}_3 & \mathbf{0}_3 & \mathbf{0}_3 \\
\mathbf{0}_3 & \mathbf{I}_3 & \mathbf{0}_3 & \mathbf{0}_3 & \mathbf{0}_3 \\
\mathbf{0}_3 & \mathbf{0}_3 & \mathbf{H}_{\eta,k} & \mathbf{0}_3 & \mathbf{0}_3
\end{bmatrix}.
\end{equation}
\noindent
Here, $\mathbf{H}_{\eta,k}$ maps the orientation error state to the Euler-angle error by
\begin{equation}
\mathbf{H}_{\eta,k} =
\begin{bmatrix}
\frac{\cos \psi_k}{\cos \theta_k} & \frac{\sin \psi_k}{\cos \theta_k} & 0 \\
-\sin \psi_k & \cos \psi_k & 0 \\
\frac{\sin \theta_k \cos \psi_k}{\cos \theta_k} &
\frac{\sin \theta_k \sin \psi_k}{\cos \theta_k} & 1
\end{bmatrix}.
\end{equation}

\noindent
 The EKF prediction error and the PiDR measurement error are defined as
\begin{align}
\mathbf{e}_{k}^{\mathrm{pred}}
&=
\mathbf{x}_{k,9}^{\mathrm{gt}}
-
\hat{\mathbf{x}}_{k|k-1,9},
\\
\mathbf{e}_{k}^{\mathrm{PiDR}}
&=
\mathbf{z}_{k}^{\mathrm{gt}}
-
\mathbf{z}_{k}^{\mathrm{PiDR}},
\end{align}
where $\mathbf{x}_{k,9}^{\mathrm{gt}}$ and $\hat{\mathbf{x}}_{k|k-1,9}$ denote the position, velocity, and orientation components of the GT and predicted EKF states, respectively. The empirical cross-covariance is estimated exclusively from the training trajectories and subsequently kept fixed during evaluation on unseen trajectories.
Moreover, the cross-covariance matrix is computed as~\cite{gres2025subspace}

\begin{equation}
\begin{aligned}
\mathbf{C}_9
&=
\operatorname{Cov}
\left(
\mathbf{e}^{\mathrm{pred}},
\mathbf{e}^{\mathrm{PiDR}}
\right)
\\
&\approx
\frac{1}{N-1}
\sum_{k=1}^{N}
\left(
\mathbf{e}_k^{\mathrm{pred}}
-
\bar{\mathbf{e}}^{\mathrm{pred}}
\right)
\left(
\mathbf{e}_k^{\mathrm{PiDR}}
-
\bar{\mathbf{e}}^{\mathrm{PiDR}}
\right)^\top .
\end{aligned}
\label{eq:crosscov}
\end{equation}


\noindent
Since the full EKF state is 15-dimensional, whereas the PiDR 
measurement is 9-dimensional, the full cross-covariance matrix is 
constructed as:

\begin{equation}
\mathbf{C}
=
\begin{bmatrix}
\mathbf{C}_9 \\
\mathbf{0}_{6 \times 9}
\end{bmatrix}
\in
\mathbb{R}^{15 \times 9}.
\end{equation}
\noindent
The zero block corresponds to the gyroscope and accelerometer bias states, which are not directly included in the PiDR measurement.

\noindent
Using the empirical cross-covariance matrix, the innovation covariance is modified as
\begin{equation}
	\mathbf{S}_k
	=
	\mathbf{H}_k
	\mathbf{P}_{k|k-1}
	\mathbf{H}_k^\top
	+
	\mathbf{R}_k
	+
	\mathbf{H}_k \mathbf{C}
	+
	\mathbf{C}^\top \mathbf{H}_k^\top .
\end{equation}
\noindent
The CCA Kalman gain is computed as
\begin{equation}
	\mathbf{K}_k
	=
	\left(
	\mathbf{P}_{k|k-1}
	\mathbf{H}_k^\top
	+
	\mathbf{C}
	\right)
	\mathbf{S}_k^{-1}.
\end{equation}
The error-state correction is then obtained as
\begin{equation}
	\delta \hat{\mathbf{x}}_k
	=
	\mathbf{K}_k
	\mathbf{r}_k .
\end{equation}
The nominal navigation state is updated using the estimated error correction, while the posterior covariance is updated as
\begin{equation}
	\mathbf{P}_{k|k}
	=
	\mathbf{P}_{k|k-1}
	-
	\mathbf{K}_k
	\mathbf{S}_k
	\mathbf{K}_k^\top .
\end{equation}
\noindent
When $\mathbf{C}=\mathbf{0}$, the proposed formulation reduces to the conventional EKF update assuming independent prediction and measurement errors.

\section{Results and Analysis}\label{sec:4}

\subsection{Datasets}
\begin{figure}[t]
\centering
\includegraphics[width=0.45\textwidth]{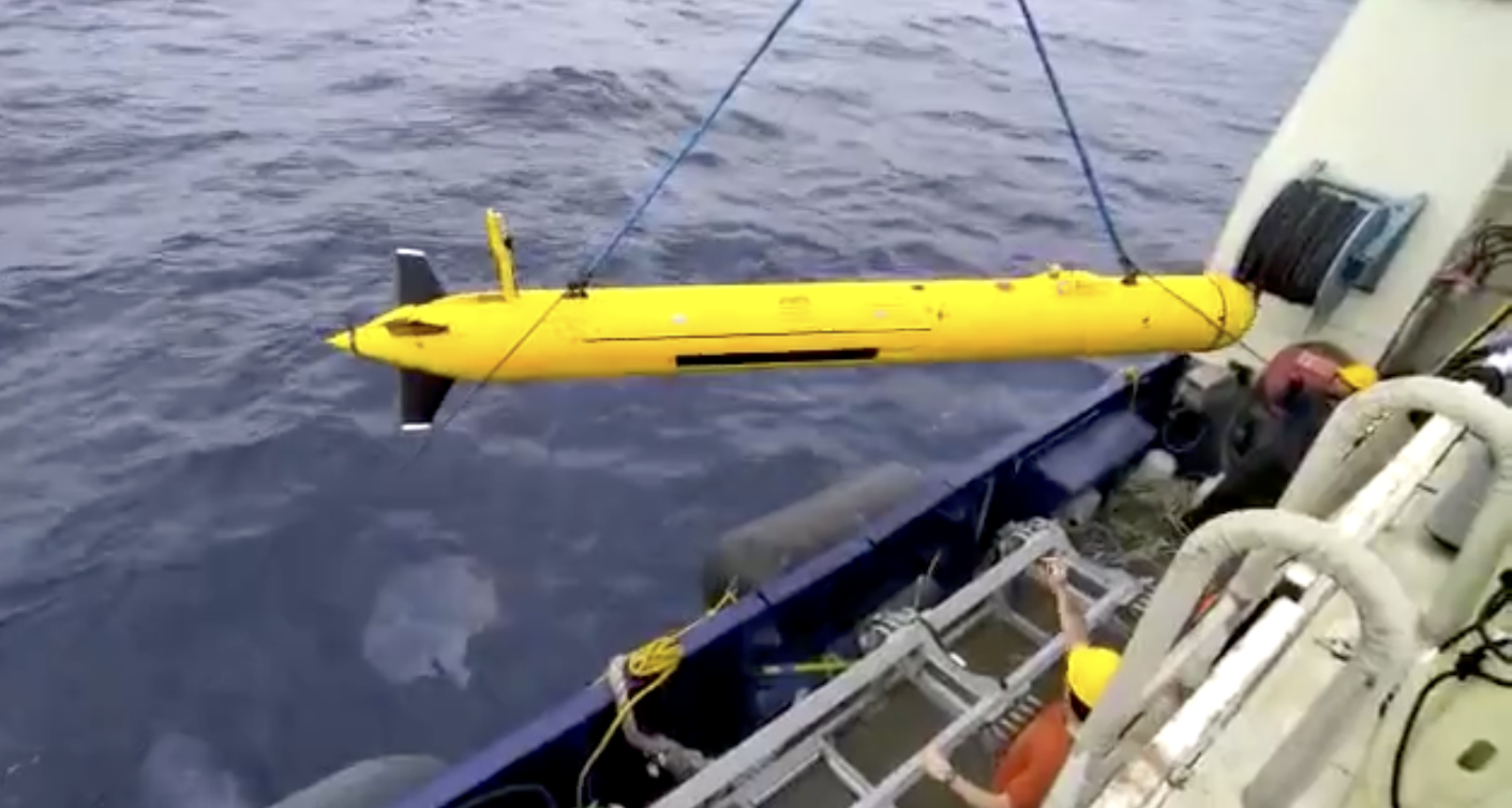}
\caption{Snapir AUV during a mission in the Mediterranean Sea. }
\label{fig:auv}
\end{figure}

\begin{figure*}[t]
\centering

\subfloat[Trajectory 2]{
\includegraphics[width=0.235\textwidth]{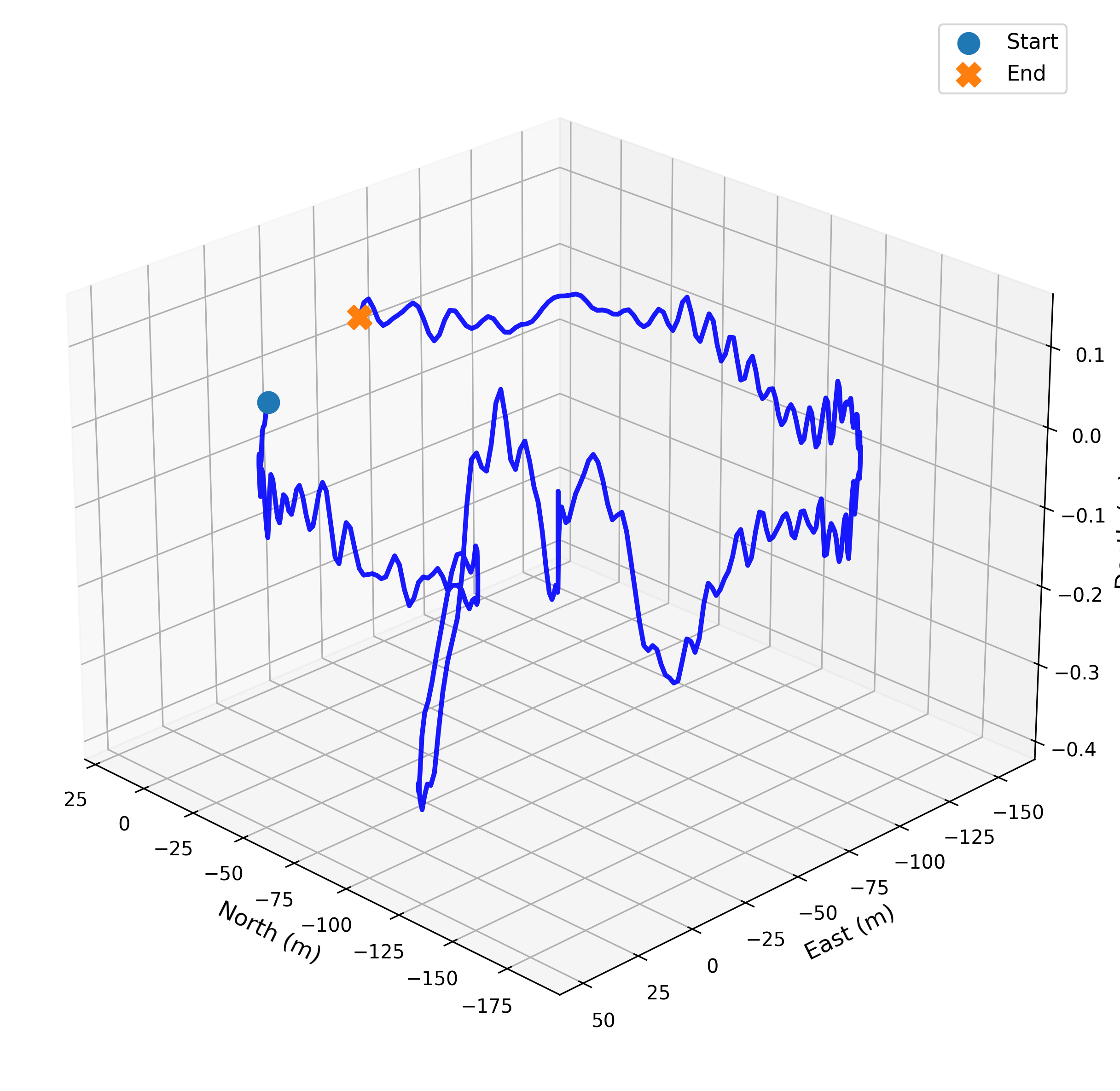}
}
\hfill
\subfloat[Trajectory 4]{
\includegraphics[width=0.235\textwidth]{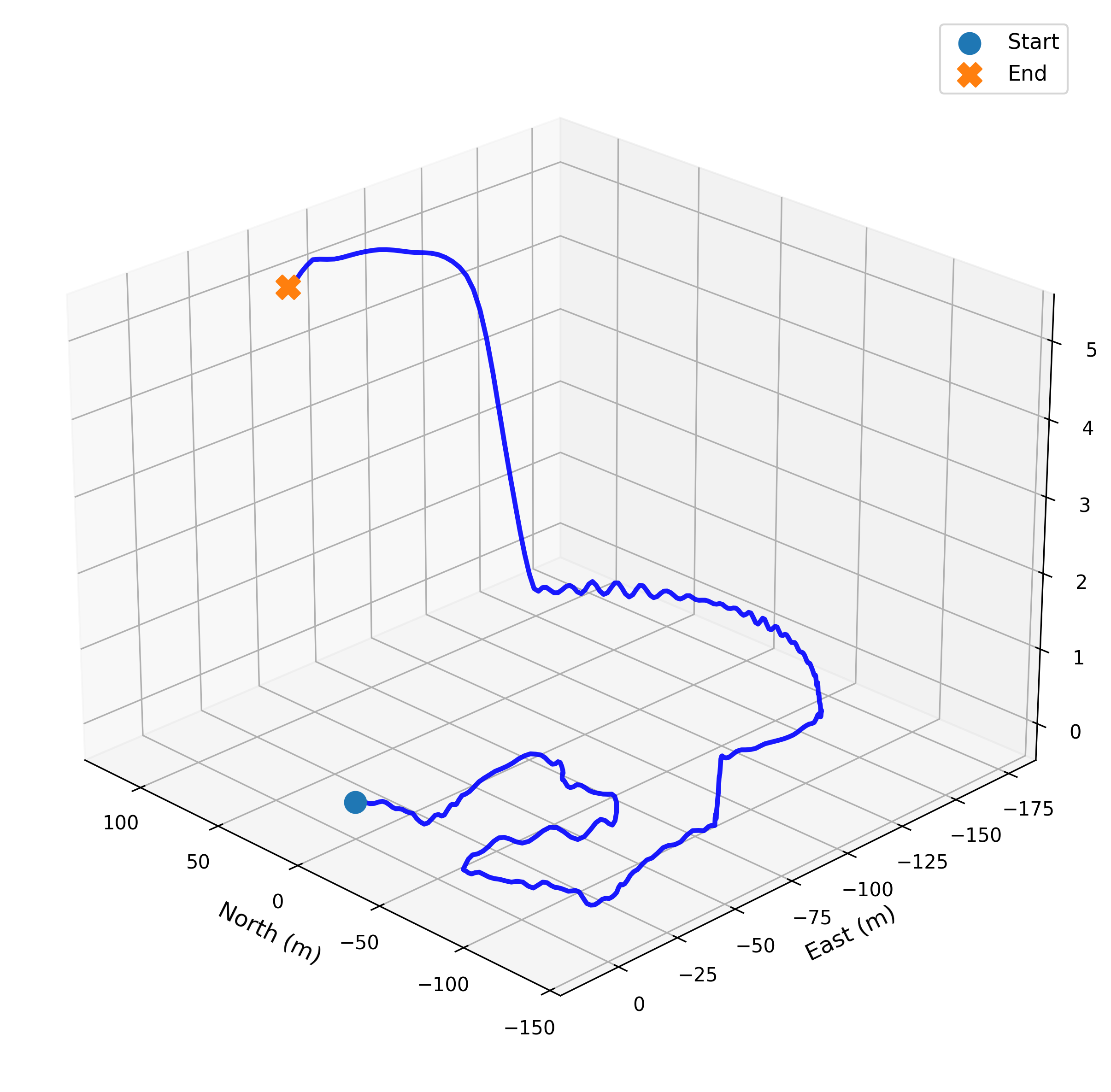}
}
\hfill
\subfloat[Trajectory 7]{
\includegraphics[width=0.235\textwidth]{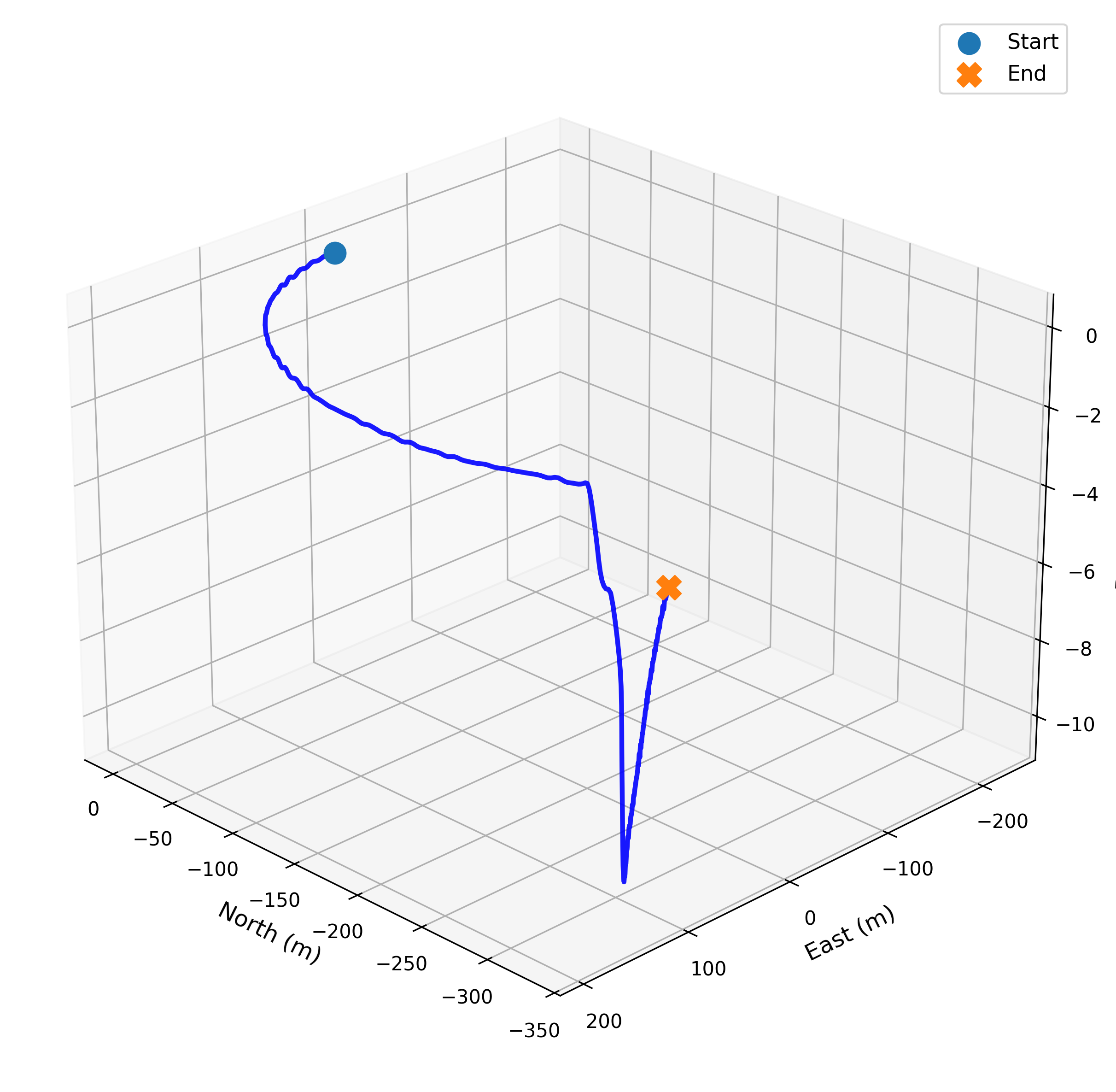}
}
\hfill
\subfloat[Trajectory 8]{
\includegraphics[width=0.235\textwidth]{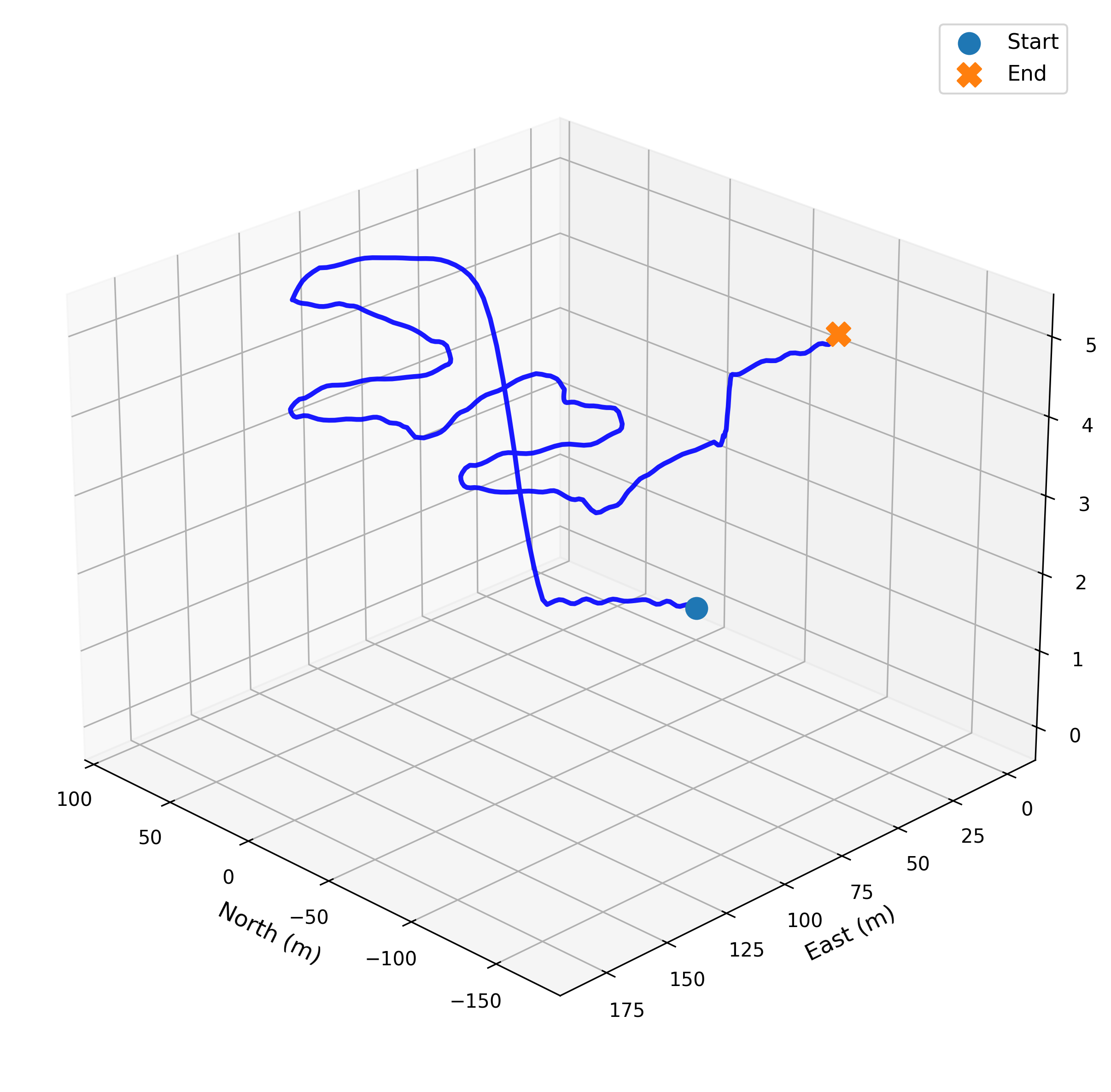}
}

\vspace{0.1cm}

\subfloat[Trajectory 10]{
\includegraphics[width=0.235\textwidth]{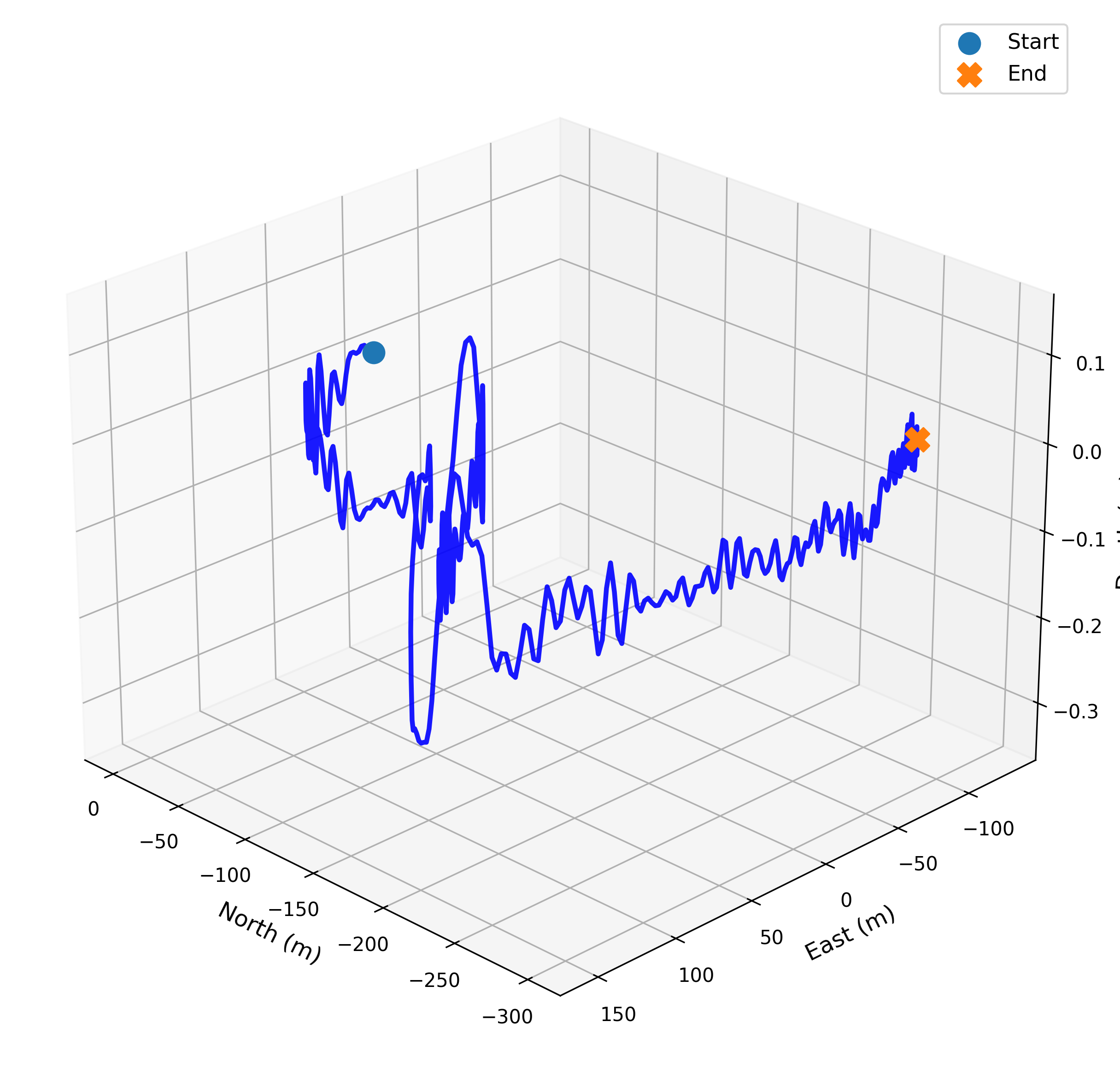}
}
\hspace{0.02\textwidth}
\subfloat[Trajectory 11]{
\includegraphics[width=0.235\textwidth]{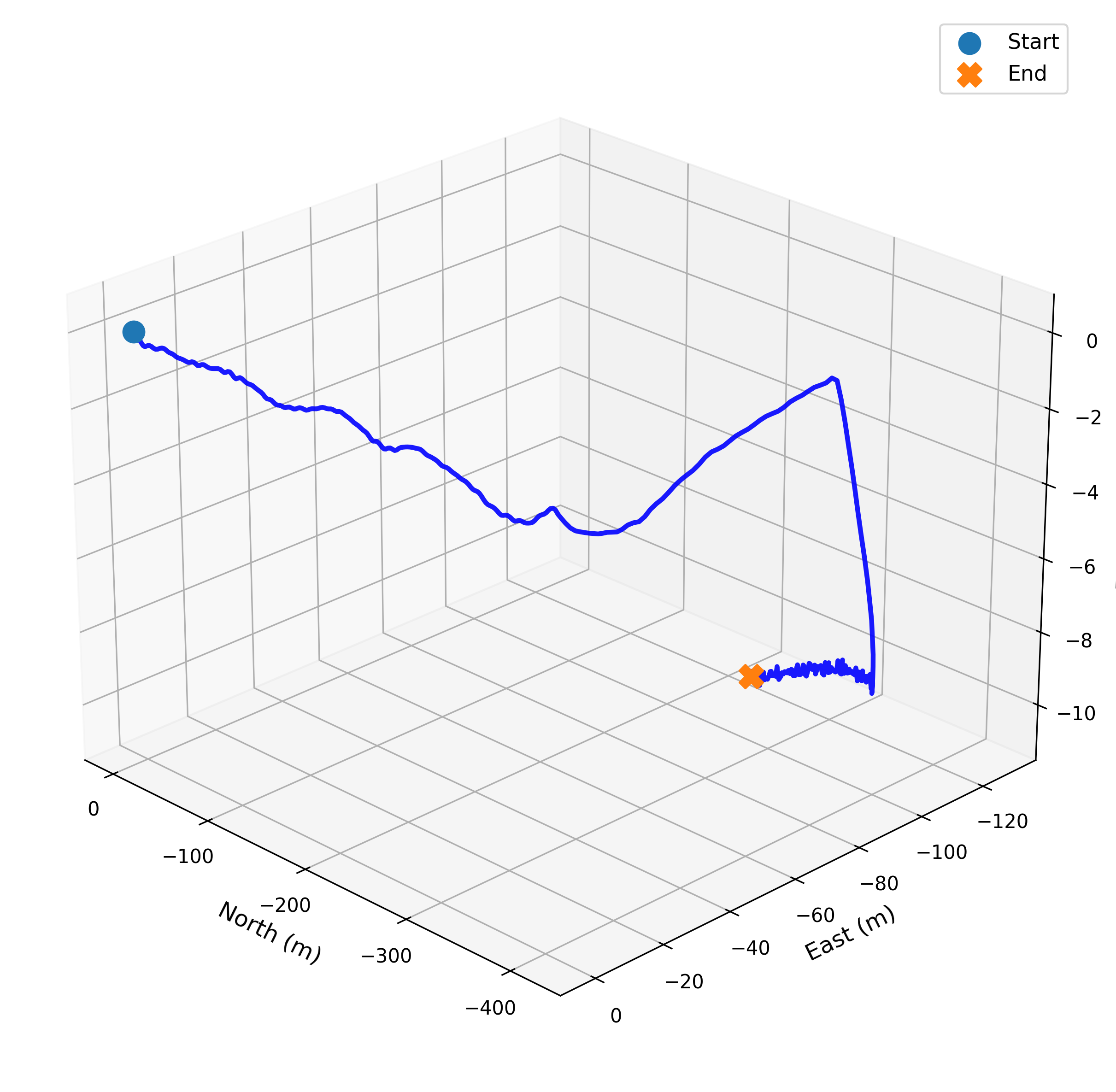}
}
\hspace{0.02\textwidth}
\subfloat[Trajectory 13]{
\includegraphics[width=0.235\textwidth]{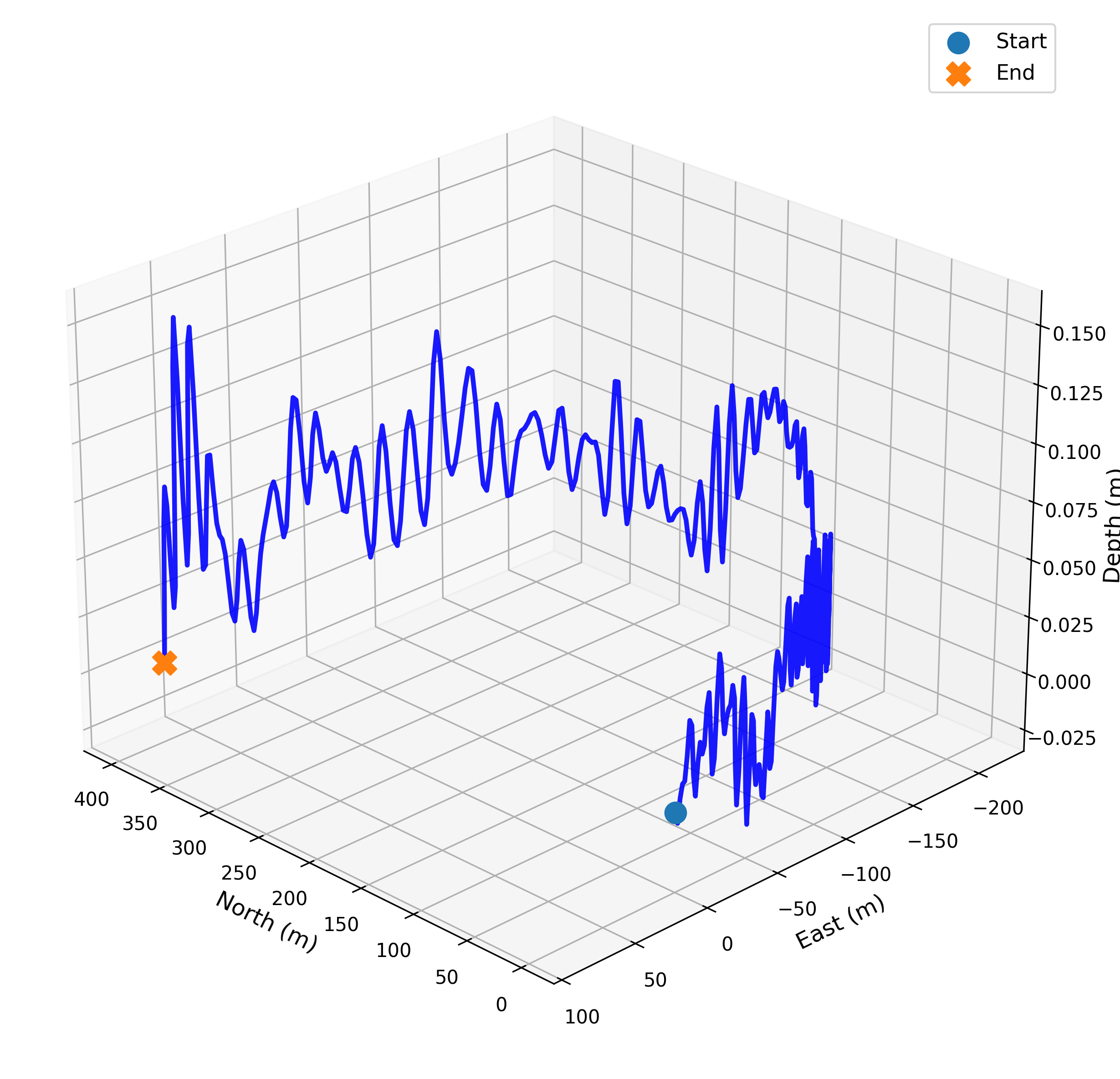}
}

\caption{GT trajectories used as unseen test missions in the three-fold cross-validation study.}
\label{fig:test_trajectories}
\end{figure*}

\noindent The dataset was collected using the University of Haifa Snapir AUV~\cite{eca_a18d_2023} in the Mediterranean Sea, Israel~\cite{cohen2024seamless}, as shown in Fig.~\ref{fig:auv}. The INS and DVL measurements were recorded at 100[Hz] and 1[Hz], respectively.
In the primary experimental setup, seven trajectories with a total duration of approximately 2800[sec] were used for training, while three trajectories totaling approximately 1200[sec] were reserved for testing. The primary training set, referred to as Set 1, consists of trajectories \#1, \#2, \#3, \#5, \#6, \#7, and \#8, while the corresponding testing trajectories are \#10, \#11, and \#13. 
For cross-validation, two additional train--test splits were considered. 
Set 2 uses trajectories \#1, \#2, \#5, \#6, \#8, \#11, and \#13 for training, with trajectories \#4, \#7, and \#10 used for testing. 
Similarly, Set 3 employs trajectories \#1, \#3, \#5, \#6, \#7, \#10, and \#12 as the training set, while trajectories \#2, \#8, and \#13 are reserved for testing. Fig.~\ref{fig:test_trajectories} shows the GT trajectories used as unseen test missions across the three cross-validation splits.

\subsection{Error Analysis}
\noindent 
The following error metrics are used to quantitatively evaluate the navigation performance.

\begin{enumerate}

\item Position root mean square error (PRMSE):
\begin{equation}
PRMSE
=
\sqrt{
\frac{1}{N}
\sum_{k=1}^{N}
\left\|
\mathbf{p}_k^{est}
-
\mathbf{p}_k^{gt}
\right\|_2^2},
\end{equation}

\item Total drift error (TDE):
\begin{equation}
TDE
=
\frac{PRMSE}{L_{gt}}
\times 100\%,
\end{equation}

\item Final displacement error (FDE):
\begin{equation}
FDE
=
\left\|
\mathbf{p}_e^{est}
-
\mathbf{p}_e^{gt}
\right\|_2,
\end{equation}

\end{enumerate}
where
$\mathbf{p}_k^{est}$ and
$\mathbf{p}_k^{gt}$ denote the estimated and GT
position vectors at time step $k$, respectively, 
$\mathbf{p}_e^{est}$ and 
$\mathbf{p}_e^{gt}$ are estimated and GT
position vectors at endpoints, respectively,
$N$ is the total number
of trajectory samples, and $L_{gt}$ is the total GT trajectory
length.

\subsection{Experimental Results}

\noindent The experiments were conducted using the configurations listed in Table~\ref{tab:pidr_params} to evaluate the effectiveness of incorporating cross-covariance information between the physics-informed measurements and the inertial navigation process model. 
To this end, the proposed approach was compared with a baseline physics-informed PiDR framework employing an external-correction EKF that assumes no correlation between the measurements and the process model~\cite{sahoo2026pidr}.

\begin{table}[!ht]
\centering
\caption{Software configuration and training hyperparameters of the proposed CCA PiDR-EKF framework.}
\label{tab:pidr_params}
\setlength{\tabcolsep}{12pt}
\renewcommand{\arraystretch}{0.92}
\begin{tabular}{ll}
\toprule
\textbf{Parameter} & \textbf{Value} \\
\midrule

GPU Model                      & NVIDIA GeForce RTX 4090 \\
GPU OS            & Linux (Debian) \\
Python Version              & 3.10 \\

Hidden Layers               & 4 \\
Neurons per Layer           & 128 \\
Activation Function         & ReLU \\
Dropout Rate                & 0.1 \\

Optimizer                   & AdamW \\
Initial Learning Rate       & $1 \times 10^{-3}$ \\
Weight Decay                & $1 \times 10^{-5}$ \\
Learning Rate Scheduler     & ReduceLROnPlateau \\
Scheduler Factor            & 0.1 \\

Batch Size                  & 512 \\
Gradient Clipping           & $\ell_2$ norm, max 1.0 \\
Collocation Points          & 1400 \\

Training Time               & $\approx 691$ s \\
Peak GPU Memory             & $\approx 1.3$ GB \\

\bottomrule
\end{tabular}
\end{table}

\noindent
The results in Table~\ref{tab:main_results} demonstrate that the proposed framework consistently outperforms the baseline approach. Compared with PiDR-EKF, the proposed correlated fusion strategy reduces 
PRMSE by approximately 34\% and TDE from 2\% to 1\%. Furthermore, the proposed method reduces the FDE by approximately 47\%.
 
 \noindent The threefold cross-validation results are incorporated in Table~\ref{tab:avg_results}. The proposed method improves performance in two of the three evaluated configurations, yielding a mean relative improvement of approximately 14\% across the three splits.
  These improvements indicate that explicitly modeling the cross-covariance between process and measurement uncertainties enhances the consistency and robustness of the navigation filter.

\begin{table}
\centering
\caption{Navigation performance comparison on unseen AUV trajectories for Test Set 1.}
\label{tab:main_results}
\begin{tabular}{lccc}
\toprule
\textbf{Method} & \textbf{PRMSE [m]}  & \textbf{TDE [\%]}  & \textbf{FDE [m]}\\
\midrule
PiDR-EKF & 11.0  & 2 & 12.3 \\

CCA PiDR-EKF (ours) & \textbf{7.3}  & \textbf{1} & \textbf{6.5} \\
\bottomrule
\end{tabular}%
\end{table}

\begin{table}
\centering
\caption{Navigation performance comparison on unseen AUV trajectories over three-fold cross-validation splits.}
\label{tab:avg_results}
\begin{tabular}{lccc}
\toprule
\textbf{Set} & \textbf{Method} & \textbf{PRMSE [m]}  & \textbf{Improvement [\%]} \\
\midrule

\multirow{2}{*}{Set 1} 
& PiDR-EKF      & 11.0 & -- \\
& CCA PiDR-EKF  (ours)  & \textbf{7.3} & \textbf{34\%} \\

\midrule

\multirow{2}{*}{Set 2} 
& PiDR-EKF       & 13.1 & -- \\
& CCA PiDR-EKF (ours)  & \textbf{10.9} & \textbf{17\%} \\

\midrule

\multirow{2}{*}{Set 3} 
& PiDR-EKF       & \textbf{12.1} & -- \\
& CCA PiDR-EKF (ours)  & 13.2 & \textbf{-9\%} \\

\bottomrule
\end{tabular}
\end{table}

\begin{figure*}[t]
\centering
\includegraphics[width=0.94\textwidth]{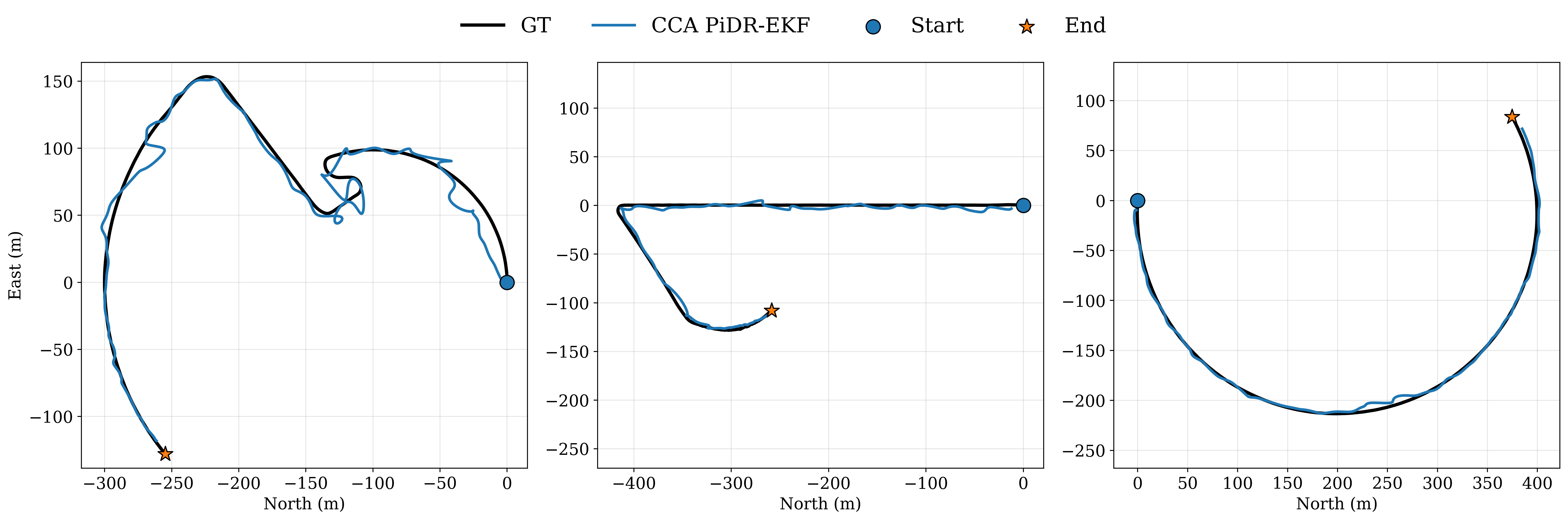}
\caption{Top view of estimated CCA PiDR-EKF trajectories for Test Set 1. }
\label{fig:test_traj}
\end{figure*}

\noindent
Fig.~\ref{fig:test_traj} presents the predicted trajectories in the North-East plane for our primary test data.
The proposed method maintains close agreement with the GT trajectory throughout the mission. 
This behavior is particularly important for long-duration underwater missions where cumulative inertial drift can severely degrade the navigation accuracy.

\noindent

\section{Conclusions}\label{sec:5}
\noindent 
This paper presented CCA PiDR-EKF, a physics-informed framework for underwater navigation. 
First, we built upon an existing physics-informed model called PiDR and then incorporated a CCA EKF formulation that explicitly accounts for the statistical dependence between inertial process noise covariance and PiDR measurement covariance.

\noindent
Experimental validation on real-world AUV datasets demonstrated that the CCA formulation improves navigation accuracy by 34\% and reduces trajectory drift to 1\%. The proposed model also achieves a 47\% improvement in endpoint accuracy. These results demonstrate that explicitly accounting for the statistical dependency between the process and measurement covariances improves navigation accuracy compared with the baseline EKF, which assumes these errors to be independent.

\noindent
Future work will focus on adaptive covariance estimation and its evaluation in long-duration AUV missions under challenging marine environments. Overall, incorporating CCA within the EKF improves both the accuracy and physical consistency during underwater inertial navigation.

\section*{Data Availability}
\noindent The dataset used in this study is publicly available at: \url{https://ansfl.marsci.haifa.ac.il/datasets}
\bibliographystyle{IEEEtran}
\bibliography{bio.bib}

@article{qiao2026auvs,
  title={{AUVs} for Seabed Surveying: {A} Comprehensive Review of Side-Scan Sonar-Based Target Detection.},
  author={Qiao, Jianan and Yu, Jiancheng and Huang, Yan and Feng, Hao and Jia, Dayu and Wang, Zhenyu and Wang, Bing},
  journal={Journal of Marine Science \& Engineering},
  volume={14},
  number={2},
  pages={145},
  year={2026}
}

@article{tziourtzioumis2026design,
  title={Design and Development of a Sensor-Enhanced Remotely Operated Underwater Vehicle ({ROUV}) Platform for Environmental Monitoring},
  author={Tziourtzioumis, Dimitrios and Minos, George and Anagnostaki, Triantafyllia and Kenanidis, Eleftherios and Kosmanis, Theodoros},
  journal={Sensors},
  volume={26},
  number={3},
  pages={905},
  year={2026},
  publisher={MDPI}
}

@article{ridao2010visual,
  title={Visual inspection of hydroelectric dams using an autonomous underwater vehicle},
  author={Ridao, Pere and Carreras, Marc and Ribas, David and Garcia, Rafael},
  journal={Journal of Field Robotics},
  volume={27},
  number={6},
  pages={759--778},
  year={2010},
  publisher={Wiley Online Library}
}

@inproceedings{tiwari2025multi,
  title={A Multi-Sensor Fusion and Deep Learning Framework for Autonomous Underwater Mine Detection},
  author={Tiwari, Brij Kishor and Ahuja, Naresh and others},
  booktitle={2025 International Conference on Electronics and Computing, Communication Networking Automation Technologies (ICEC2NT)},
  pages={1--5},
  year={2025},
  organization={IEEE}
}

@inproceedings{barrett2010autonomous,
  title={Autonomous Underwater Vehicle ({AUV}) for mapping marine biodiversity in coastal and shelf waters: Implications for marine management},
  author={Barrett, Neville and Seiler, Jan and Anderson, Tara and Williams, Stefan and Nichol, Scott and Hill, S Nicole},
  booktitle={OCEANS'10 IEEE SYDNEY},
  pages={1--6},
  year={2010},
  organization={IEEE}
}

@article{zhang2025underwater,
  title={Underwater {DVL} Optimization Network {(UDON)}: A Learning-Based {DVL} Velocity Optimizing Method for Underwater Navigation},
  author={Zhang, Feihu and Zhao, Shaoping and Li, Lu and Cao, Chun},
  journal={Drones},
  volume={9},
  number={1},
  pages={56},
  year={2025},
  publisher={MDPI}
}

@article{miao2026physics,
  title={Physics-guided adaptive {UKF} for robust {AUV} integrated navigation under degraded underwater observations},
  author={Miao, Yunhong and Liu, Xiaojie and Sun, Yu and Liu, Xiaochen and Shen, Chong and Wang, Chenguang and Tang, Jun and Liu, Jun},
  journal={Ocean Engineering},
  volume={362},
  pages={126542},
  year={2026},
  publisher={Elsevier}
}

@misc{eca_a18d_2023,
  author       = {{ECA Group}},
  title        = {{A18-D AUV: Autonomous Underwater Vehicle}},
  year         = {2023},
  howpublished = {\url{https://www.ecagroup.com/en/solutions/a18-d-auv-autonomous-underwater-vehicle}},
  note         = {Accessed: Dec. 2025}
}

@book{farrell2008aided,
	title={Aided navigation: {GPS} with high rate sensors},
	author={Farrell, Jay},
	year={2008},
	publisher={McGraw-Hill, Inc.}
}

@article{sahoo2026pidr,
  title={{PiDR}: Physics-Informed Inertial Dead Reckoning for Autonomous Platforms},
  author={Sahoo, Arup Kumar and Klein, Itzik},
  journal={arXiv preprint arXiv:2601.03040},
  year={2026}
}

@article{gres2025subspace,
  title={Subspace-based noise covariance estimation for {Kalman} filter in virtual sensing applications},
  author={Gre{\'s}, Szymon and D{\"o}hler, Michael and Dertimanis, Vasilis K and Chatzi, Eleni N},
  journal={Mechanical Systems and Signal Processing},
  volume={222},
  pages={111772},
  year={2025},
  publisher={Elsevier}
}

@inproceedings{cohen2025enhancing,
  title={Enhancing Underwater Navigation through Cross-Correlation-Aware Deep {INS/DVL} Fusion},
  author={Cohen, Nadav and Klein, Itzik},
  booktitle={OCEANS 2025, Chicago},
  year={2025},
  organization={IEEE}
}

@article{damari2026resalignnet,
  title={{ResAlignNet}: A data-driven approach for {INS/DVL} alignment},
  author={Damari, Guy and Klein, Itzik},
  journal={Ocean Engineering},
  volume={356},
  pages={125277},
  year={2026},
  publisher={Elsevier}
}

@article{yampolsky2025dcnet,
  title={{DCNet}: A data-driven framework for {DVL} calibration},
  author={Yampolsky, Zeev and Klein, Itzik},
  journal={Applied Ocean Research},
  volume={158},
  pages={104525},
  year={2025},
  publisher={Elsevier}
}

@article{batovs2026dmian,
  title={{DMIAN}: Deep learning-based Multi-{IMU} fusion for enhanced marine aided navigation},
  author={Batos, Matko and Nad, Dhula},
  journal={Control Engineering Practice},
  volume={173},
  pages={106991},
  year={2026},
  publisher={Elsevier}
}

@article{levy2026adaptive,
  title={Adaptive neural unscented {Kalman }filter},
  author={Levy, Amit and Klein, Itzik},
  journal={IEEE Transactions on Intelligent Vehicles},
  year={2026},
  publisher={IEEE}
}

@book{bar2001estimation,
  title={Estimation with applications to tracking and navigation: {T}heory, algorithms and software},
  author={Bar-Shalom, Yaakov and Li, X Rong and Kirubarajan, Thiagalingam},
  year={2001},
  publisher={John Wiley \& Sons}
}

@inproceedings{klein2020continuous,
  title={Continuous {INS/DVL} fusion in situations of {DVL} outages},
  author={Klein, Itzik and Lipman, Yeshaya},
  booktitle={2020 IEEE/OES Autonomous Underwater Vehicles Symposium (AUV)},
  pages={1--6},
  year={2020},
  organization={IEEE}
}

@article{kang2026hybrid,
  title={{A} hybrid-kernel-based adaptive robust {Kalman} filter for {INS/DVL} integrated underwater navigation},
  author={Kang, Le and He, Kunpeng and Zhao, Jinyue and Wang, Xiangdong and Tan, Panlong},
  journal={Ocean Engineering},
  volume={350},
  pages={124269},
  year={2026},
  publisher={Elsevier}
}

@article{sirenden2026review,
  title={A review of underwater navigation methods and models for autonomous vehicles using {FPGA}},
  author={Sirenden, Bernadus H and Susanti, Yanti and Joyosemito, Ibnu Susanto and Nurcahyono, Dinar and Sari, Rodiah Nurbaya and Affandi, Yusuf and Wicaksono, Arief and others},
  journal={Ocean Engineering},
  volume={354},
  pages={124827},
  year={2026},
  publisher={Elsevier}
}

@article{zhang2023autonomous,
  title={Autonomous underwater vehicle navigation: {A} review},
  author={Zhang, Bingbing and Ji, Daxiong and Liu, Shuo and Zhu, Xinke and Xu, Wen},
  journal={Ocean Engineering},
  volume={273},
  pages={113861},
  year={2023},
  publisher={Elsevier}
}

@article{cohen2024seamless,
  title={Seamless underwater navigation with limited {Doppler} velocity log measurements},
  author={Cohen, Nadav and Klein, Itzik},
  journal={IEEE Transactions on Intelligent Vehicles}, pages={1-12},
  year={2024},
  publisher={IEEE}
}

@book{chakraverty2025artificial,
  title={Artificial Neural Networks and Type-2 Fuzzy Set: Elements of Soft Computing and Its Applications},
  author={Chakraverty, Snehashish and Sahoo, Arup Kumar and Mohapatra, Dhabaleswar},
  year={2025},
  publisher={Elsevier}
}

@book{titterton2004strapdown,
	title={Strapdown inertial navigation technology},
	author={Titterton, David and Weston, John L},
	volume={17},
	year={2004},
	publisher={IET}
}

@inproceedings{majumder2024safe,
  title={Safe navigation of autonomous underwater vehicles using physics-informed neural networks},
  author={Majumder, Rudrashis and Makam, Rajini and Mane, Pruthviraj and KS, Bharathwaj and Sundaram, Suresh},
  booktitle={OCEANS 2024-Singapore},
  pages={1--6},
  year={2024},
  organization={IEEE}
}

@article{raissi2019physics,
	title={Physics-informed neural networks: A deep learning framework for solving forward and inverse problems involving nonlinear partial differential equations},
	author={Raissi, Maziar and Perdikaris, Paris and Karniadakis, George E},
	journal={Journal of Computational Physics},
	volume={378},
	pages={686--707},
	year={2019},
	publisher={Elsevier}
}

@article{sahoo2025cl,
  title={{CL-PINN}: A Physics-informed Neural Networks Framework for Equatorial Tsunami Wave Propagation in Geophysical Ocean},
  author={Sahoo, Arup Kumar and Sahoo, Swarup Kumar and Chakraverty, S},
  journal={IEEE Access},
  year={2025},
  publisher={IEEE}
}

\end{document}